\documentclass{article}
\usepackage{iclr2027_conference,times}

\usepackage{amsmath,amsfonts,bm}

\def\eqref#1{equation~\ref{#1}}
\def\1{\bm{1}}

\DeclareMathAlphabet{\mathsfit}{\encodingdefault}{\sfdefault}{m}{sl}
\SetMathAlphabet{\mathsfit}{bold}{\encodingdefault}{\sfdefault}{bx}{n}

\usepackage{float}
\usepackage[hidelinks]{hyperref}
\usepackage{url}
\usepackage{booktabs}

\usepackage{multirow}
\usepackage[table]{xcolor}
\usepackage{graphicx}
\usepackage{makecell}
\usepackage{amsmath}
\usepackage{amsfonts}
\usepackage{amssymb}
\usepackage{pifont}
\usepackage{wrapfig}

\newcommand{\blue}[1]{\textcolor{blue}{#1}}

\title{TRPQuant: Token Rearrangement and Channel Pruning for Quantizing Large Vision-Language Models}

\author{
Yi Zhong$^{1,2}$, \quad
Haotong Qin$^{3}$, \quad
Xindong Zhang$^{2}$, \quad
Lei Zhang$^{2,3}$, \quad
Guolei Sun$^{1}$\thanks{Corresponding author: Guolei Sun,
\texttt{sunguolei.kaust@gmail.com}.}
\\[5pt]
$^{1}$ VCIP, College of Computer Science, Nankai University \\
$^{2}$ OPPO Research Institute \\
$^{3}$ Department of Computing, Hong Kong Polytechnic University
}

\iclrfinalcopy
\begin{document}

\maketitle
\lhead{Preprint}

\begin{abstract}
High memory and computation costs prevent the practical edge deployment of vision-language models (VLMs). Post-training quantization (PTQ) offers a promising solution without expensive retraining. Given the visual and textual inputs in VLMs, existing methods typically adopt modality-level token partitioning and processing. However, they treat tokens uniformly within each modality, overlooking intra-modality activation distribution differences. This coarse-grained strategy leads to degraded accuracy and redundant computation under low-bit quantization. We propose \textbf{TRPQuant}, a new framework that addresses these limitations through \textbf{T}oken \textbf{R}earrangement and Channel \textbf{P}runing, enabling fine-grained token grouping and computation reduction. Specifically, TRPQuant classifies tokens into Dense, Intermediate, and Sparse groups based on their activation patterns and applies tailored quantization strategies accordingly: dense tokens preserve full channels and go through the standard branch, sparse tokens are routed to the sparse branch with channel pruning to reduce computation, and intermediate tokens combine both mechanisms via dual-branch processing. Extensive experiments on mainstream VLMs demonstrate that TRPQuant achieves strong quantization accuracy. Notably, TRPQuant preserves 94.1\% of FP16 performance under the challenging W3A3 setting (69.9 vs. 74.3) on Qwen2.5-VL-7B, pushing the frontier for ultra-low-bit quantization. Our code will be available at \url{https://github.com/EMVision-NK/TRPQuant}.
\end{abstract}

\section{Introduction}

Vision-language models~\citep{bai2023qwen,liu2023visual} have demonstrated strong capabilities in understanding and reasoning over multimodal inputs~\citep{antol2015vqa,li2016visual,you2016image,herdade2019image,lu2022learn,yang2025r1}, enabling applications ranging from visual question answering to embodied AI~\citep{ma2026survey}. However, their growing scale poses significant challenges for deployment on edge devices and resource-constrained environments. Post-training quantization (PTQ) compresses pretrained models by converting floating-point weights and activations into low-bit representations, reducing memory footprint and accelerating inference without costly retraining.

Despite its general effectiveness, applying PTQ to VLMs remains highly challenging due to the heterogeneous activation distributions. Existing VLM PTQ methods typically partition tokens by modality and apply separate quantization strategies to vision and text tokens~\citep{li2025mbq,yu2025mquant,hu2026masquant}. Although effective, these methods overlook a crucial consideration: tokens within the same modality may exhibit significantly different activation patterns.
After carefully studying the distributions of vision and text tokens, we have the following observations. Most text tokens show dense activations with high values across many channels, yet a minority display sparse, long-tailed distributions dominated by a few high-magnitude channels. In contrast, most vision tokens exhibit sparse distributions, while a subset shows dense activation patterns.

Ignoring such distributional differences and treating tokens based solely on their modality can lead to accuracy degradation under aggressive quantization. In addition, since modality-level partitioning is coarse-grained, most methods still perform full-channel quantization computation for all tokens, resulting in redundant computation and extra quantization errors.

To solve these problems, we propose \textbf{TRPQuant}, a token-adaptive PTQ approach for VLMs.
{At its core, TRPQuant introduces \textbf{T}oken \textbf{R}earrangement (\textbf{TR}), which moves beyond coarse modality-level partitioning by identifying a fixed active-channel set per layer and grouping tokens into \textit{Dense}, \textit{Intermediate}, and \textit{Sparse} groups according to their distribution characteristics.}
Dense tokens follow the standard quantization path to preserve cross-channel dependencies, {in contrast sparse tokens are routed to a sparse path equipped with the \textbf{C}hannel \textbf{P}runing (\textbf{CP}), which prunes inactive channels to reduce computation.} Intermediate tokens are decomposed into active and inactive components and processed through both paths, preserving high-energy outliers and distributed features. By adapting the quantization paths and computation to each token group, TRPQuant achieves a favorable trade-off between efficiency and accuracy.

Overall, our contributions are summarized as follows:
\begin{itemize}
\vspace{-0.22cm}
\item We identify substantial intra-modality activation heterogeneity in VLMs, where tokens within the same modality show distinct patterns beyond modality partitioning.
\vspace{-0.1cm}
\item We propose TRPQuant, a novel quantization framework that includes token rearrangement and channel pruning.
\vspace{-0.1cm}
\item We obtain strong and competitive results on Qwen2.5-VL, Qwen3-VL, and LLaVA-v1.5 across diverse benchmarks. TRPQuant delivers near-FP16 accuracy at W4A4 and remains robust under W3A3 quantization. On Qwen3-VL-8B, it scores 69.1 on average at W3A3, compared with 74.1 for FP16.
\end{itemize}

\section{Related Work}
\subsection{LLM Quantization}
Quantization is widely used to reduce the storage and inference cost of large language models. Depending on when the low-precision constraint is introduced, existing methods can be categorized into quantization-aware training (QAT)~\citep{bondarenko2024low, chen2025efficientqat, liu2024llm} and post-training quantization (PTQ)~\citep{song2025achieving,wang2026sliderquant,sharify2024post}. Recent QAT methods improve low-bit training from different perspectives. For example, Attn-QAT~\citep{zhang2026attn} introduces FP4 attention-specific QAT to address the precision inconsistency in FlashAttention. ~\citet{dremov2025compute} derive scaling laws to
predict the optimal compute split between full-precision training and QAT under fixed budgets; BBQ~\citep{yang2026boosting} proposes an information-theoretic QAPT scheme for hardware-friendly low-precision formats.
Compared with QAT, PTQ is more deployment-friendly since it does not require retraining. Early PTQ methods mainly focus on weight-only quantization while keeping activations in high precision~\citep{dettmers2023spqr,lin2024awq, zheng2024mixllm, hu2025moequant, li2024norm, xu2025rwkvquant}. Recently, weight-activation quantization has become a practical but challenging setting~\citep{ma2024affinequant, zhao2025aser, li2023fptq, hu2024llm, hu2025ostquant, wei2022outlier, zhang2024qqq, yao2023zeroquant}. Representative methods alleviate quantization difficulty through smoothing transformations~\citep{xiao2023smoothquant}, learnable clipping and equivalent transformations~\citep{shao2023omniquant}, or rotations~\citep{liu2024spinquant, ashkboos2024quarot}.

\subsection{VLM Quantization}
Extending quantization from LLMs to VLMs is inherently challenging due to the heterogeneous statistics of vision and text tokens, as well as the markedly different quantization sensitivities of visual and language modules. Similar to vanilla LLM quantization, existing VLM quantization methods mainly follow QAT or PTQ. SPEED-Q~\citep{guo2026speed} proposes a staged distillation-based QAT scheme to greatly reduce the sensitivity gap between visual and language modules. Recent PTQ methods exploit fine-grained token or modality differences carefully~\citep{xie2024advancing, yu2025mquant, wang2026bi}. For instance, VLMQ~\citep{xue2025vlmq} uses gradient-based token importance to preserve salient visual information, VLM-PTQ~\citep{deng2026vlm} improves Hessian-based weight compensation, MBQ~\citep{li2025mbq} balances quantization reconstruction loss according to the gradient sensitivities of visual and language modalities, and MASQuant~\citep{hu2026masquant} introduces modality-aware smoothing for intrinsically heterogeneous modalities. {SplitQ~\citep{zhong2026breaking} addresses cross-modal heterogeneity through modality-specific outlier-channel decoupling and adaptive cross-modal calibration. QIG~\citep{xiang2026fine} uses token-level sensitivity to weight calibration reconstruction errors, whereas Quant Experts~\citep{jia2026quant} uses shared and routed low-rank experts for error compensation. TRPQuant instead uses activation energy to classify tokens into three groups: dense, intermediate, and sparse. This routing also enables inactive-channel pruning for sparse tokens, explicitly coupling token adaptation with computation reduction.}

\begin{figure}[t]
\centering
\includegraphics[width=\linewidth]{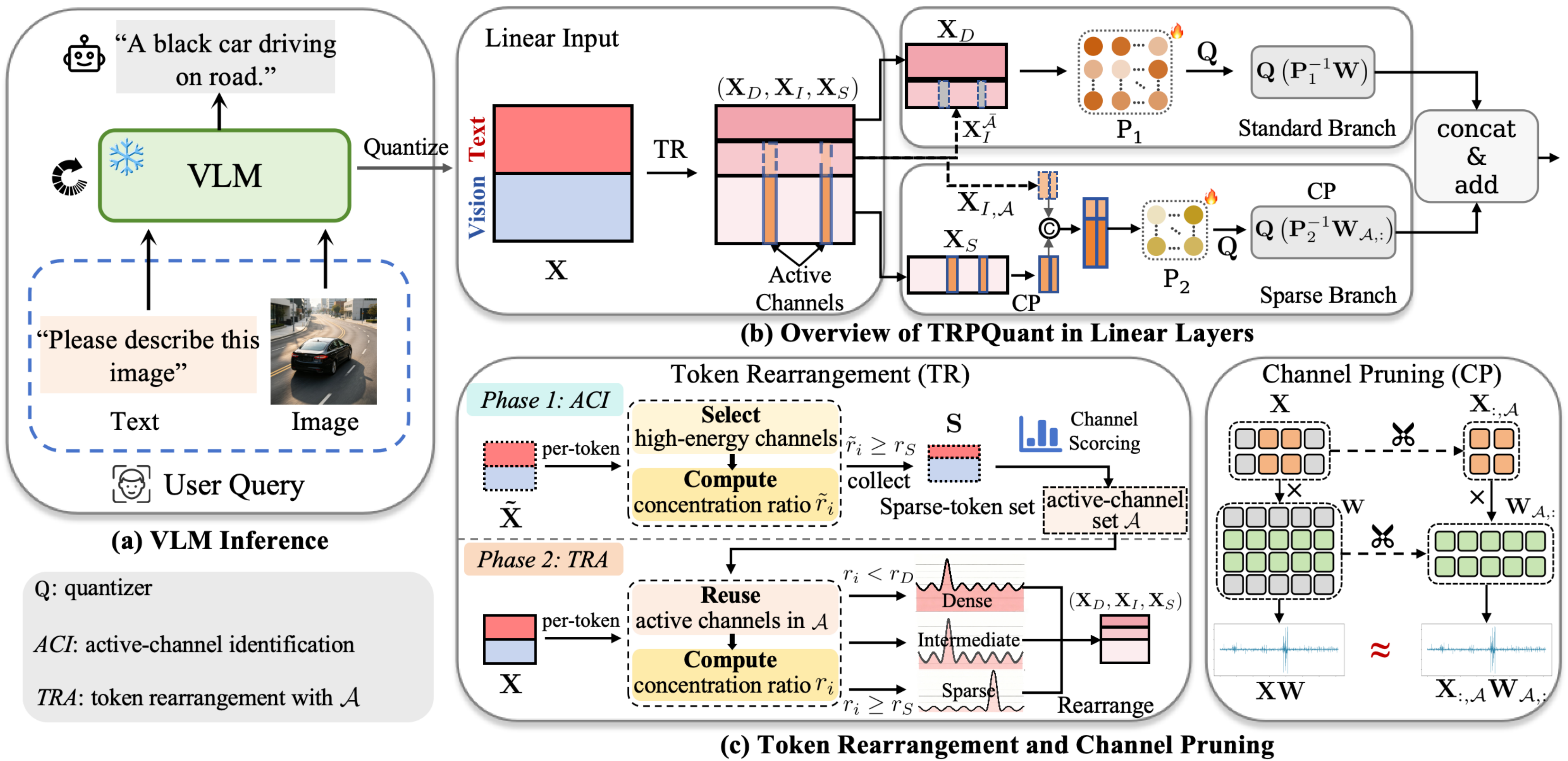}
\vspace{-0.6cm}
\caption{{Overview of TRPQuant. \textbf{(a)} VLM inference pipeline. \textbf{(b)} TRPQuant in a linear layer: \textbf{T}oken \textbf{R}earrangement (TR) classifies input tokens into \textbf{Dense}, \textbf{Intermediate}, and \textbf{Sparse} groups through \textit{ACI} and \textit{TRA}; Dense tokens follow the standard branch; Sparse tokens undergo \textbf{C}hannel \textbf{P}runing (CP) and follow the sparse branch; Intermediate tokens are processed by both branches. Their outputs are then aggregated to produce the layer output. \textbf{(c)} Detailed processes of TR and CP. $\mathbf{P}_1$ and $\mathbf{P}_2$ denote the full-space (all channels) and subspace (only active channels) transformations. }}
\label{fig:overview}
\vspace{-10pt}
\end{figure}

\section{Preliminaries}
\label{sec:preliminaries}

\textbf{Quantization} maps high-precision tensors to low-precision representations. For uniform integer quantization~\citep{jacob2018quantization}, given a floating-point tensor $\mathbf{X}$, the $N$-bit quantization-dequantization operator is defined as:
{\small
\begin{equation}
Q(\mathbf{X})
=
\left(
\operatorname{clamp}
\left(
\left\lfloor \mathbf{X}/\Delta \right\rceil + z,
q_{\min},
q_{\max}
\right)
- z
\right) \Delta ,
\label{eq:quant_def}
\end{equation}
}
where $\Delta =
\frac{\max(|\mathbf{X}|)}{2^{N-1}-1}$ is the scaling factor, $z$ is the zero-point, $\lfloor\cdot\rceil$ denotes the round-to-nearest operator, and $\operatorname{clamp}(\cdot)$ clips values to $[q_{\min},q_{\max}]$.
Consider a linear layer $\mathbf{Y} = \mathbf{X}\mathbf{W}$,
where $\mathbf{X}\in\mathbb{R}^{T\times D_{\mathrm{in}}}$ and $\mathbf{W}\in\mathbb{R}^{D_{\mathrm{in}}\times D_{\mathrm{out}}}$ denote the input tensor and weight matrix, respectively. The quantization of this layer can be represented as: $\widehat{\mathbf{Y}}=Q(\mathbf{X})Q(\mathbf{W})$.

Since $\mathbf{X}$ and $\mathbf{W}$ may contain outliers across channels, recent methods~\citep{xiao2023smoothquant,sun2024flatquant} introduce an invertible matrix $\mathbf{P}\in\mathbb{R}^{D_{\mathrm{in}}\times D_{\mathrm{in}}}$, given by:
{\small
\begin{equation}
\widehat{\mathbf{Y}}
=
Q(\mathbf{X}\mathbf{P})
Q(\mathbf{P}^{-1}\mathbf{W}),
\label{eq:comp_invariance}
\end{equation}}
where $\mathbf{P}$ smooths or redistributes channels between activations and weights to improve quantization friendliness. The transformation $\mathbf{P}$ is typically optimized on calibration data by minimizing MSE between $\widehat{\mathbf{Y}}$ and $\mathbf{Y}$.
For simplicity, we define $\mathrm{W}x\mathrm{A}y$ to denote $x$-bit weights and $y$-bit activations.

\section{Methodology}
\label{sec:method}

\subsection{Overview}
\label{subsec:overview}

TRPQuant is a PTQ framework for VLMs that addresses the limitations of modality-level partitioning in quantization. Instead of uniformly processing tokens within each modality, TRPQuant groups and rearranges tokens based on their energy concentration. This enables fine-grained, token-specific quantization paths tailored to their activation characteristics.

Without loss of generality, consider a linear layer with input activation $\mathbf{X}\in\mathbb{R}^{T\times D_{\mathrm{in}}}$ and weight matrix $\mathbf{W}\in\mathbb{R}^{D_{\mathrm{in}}\times D_{\mathrm{out}}}$, where $\mathbf{X}$ contains $T$ vision and text tokens. As illustrated in Fig.~\ref{fig:overview}(b), the proposed TRPQuant processes this layer through the \textbf{T}oken \textbf{R}earrangement (\textbf{TR}) module, which classifies tokens into three groups based on their activation patterns: \textbf{Dense}, \textbf{Intermediate}, and \textbf{Sparse}. Tokens of each group are then rearranged to enable branch-specific quantized computation:
\begin{itemize}
    \vspace{-0.22cm}
    \item \textbf{Dense} tokens exhibit broadly distributed activations across many channels. These tokens are processed by the \textit{standard branch}, which applies a full-space transformation $\mathbf{P}_1$ to adapt the full-channel activations and weights.
    \vspace{-0.1cm}
    \item \textbf{Sparse} tokens concentrate most activation energy predominantly in a small subset of channels, and are routed to the \textit{sparse branch}. Inactive channels of sparse tokens are first removed by \textbf{C}hannel \textbf{P}runing (\textbf{CP}) to effectively reduce computation. These tokens are further processed by transformation-based quantization with a learnable transformation matrix $\mathbf{P}_2$ on active-channel subspace.
    \vspace{-0.1cm}
    \item \textbf{Intermediate} tokens exhibit mixed characteristics: their active channels are processed by the sparse branch, while the remaining ones are processed by the standard branch.
    \vspace{-0.3cm}
\end{itemize}
The outputs from both branches are finally aggregated to produce the layer output.
Fig.~\ref{fig:overview}(c) further illustrates the detailed processes of TR and CP.

\subsection{Token Rearrangement}
\label{subsec:token_rearrangement}

\begin{wrapfigure}{r}{0.58\textwidth}
    \centering
    \vspace{-30pt}
    \includegraphics[width=\linewidth]{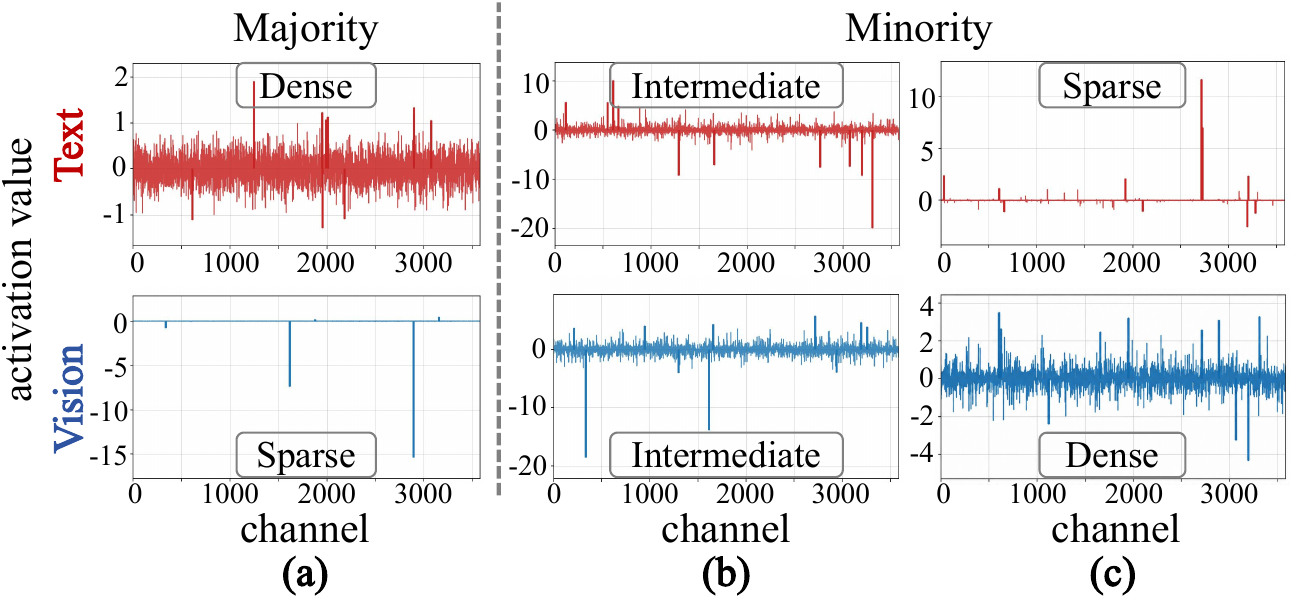}
    \vspace{-20pt}
    \caption{Activation distributions of the 11th transformer block of Qwen2.5-VL-7B. \textbf{(a)} The majority (86\%) of text and vision tokens exhibit dense and sparse patterns, respectively. \textbf{(b)} A minority (9\%) of tokens from both modalities show intermediate patterns. \textbf{(c)} A small subset (5\%) of tokens show atypical patterns, i.e., sparse pattern for text tokens and dense pattern for vision tokens.}
    \vspace{-10pt}
    \label{fig:fig2a}
\end{wrapfigure}
\textbf{Motivation.}
{VLMs process two distinct input modalities.
Accordingly, prior methods often adopt modality-level token partitioning, which first separates vision and text tokens into different groups and then applies modality-specific strategies to improve the performance of PTQ~\citep{li2025mbq,yu2025mquant,hu2026masquant}.}
However, such coarse partitioning overlooks significant intra-modality differences in activation patterns.
As illustrated in Fig.~\ref{fig:fig2a}, we observe three representative phenomena:
\blue{\ding{192}}
The majority of text tokens exhibit dense distributions, characterized by relatively high responses across many channels. In contrast, most vision tokens show sparse activations dominated by a few high-magnitude channels, with the remaining channels close to zero.
\blue{\ding{193}} A minority of tokens from both modalities display intermediate activation patterns lying between the typical dense and sparse patterns.
\blue{\ding{194}} A small subset of tokens exhibits an activation pattern resembling that of the majority of tokens in the other modality, e.g., text tokens with sparse patterns.
Table~\ref{tab:token_routing_stats} summarizes modality-wise
token proportions of three groups across all transformer blocks of various VLMs.
The trends in all three models are consistent with the local observation in Fig.~\ref{fig:fig2a}. These findings indicate that modality labels provide only a coarse descriptor for token-level distribution, whereas channel energy concentration provides a more precise criterion for distinguishing tokens.

\begin{wraptable}{R}{0.49\textwidth}
\centering
\vspace{-12pt}
\caption{Proportions of dense, intermediate, and sparse tokens
within each modality across all Transformer blocks of three models.
}
\label{tab:token_routing_stats}

\small
\setlength{\tabcolsep}{2.5pt}
\renewcommand{\arraystretch}{0.88}

\begin{tabular*}{\linewidth}{@{\extracolsep{\fill}}l|c|ccc@{}}
\toprule
Model & Modality & Dense & Interm. & Sparse \\
\midrule
\multirow{2}{*}{Qwen2.5-VL-7B}
& Text   & \textbf{85.0}\% & 6.7\%  & 8.3\% \\
& Vision & 7.5\%  & 7.2\%  & \textbf{85.3}\% \\
\midrule
\multirow{2}{*}{Qwen3-VL-8B}
& Text   & \textbf{87.1}\% & 8.0\%  & 4.9\% \\
& Vision & 5.3\%  & 10.5\% & \textbf{84.2}\% \\
\midrule
\multirow{2}{*}{LLaVA-v1.5-7B}
& Text   & \textbf{80.3}\% & 13.1\% & 6.6\% \\
& Vision & 15.4\% & 20.5\% & \textbf{64.1}\% \\
\bottomrule
\end{tabular*}
\vspace{-17pt}
\end{wraptable}
Motivated by this insight, we propose Token Rearrangement (TR), which categorizes tokens based on their channel-wise energy concentration.
{Compared with modality-level partitioning, TR produces more homogeneous token groups, thereby reducing intra-group distribution variance and facilitating subsequent branch-specific quantization.}

\noindent\textbf{TR Process.}
Token Rearrangement consists of two phases.
\ding{192}~Phase 1: runs once before PTQ calibration to obtain the fixed active-channel set $\mathcal{A}$ from activations on the calibration set.
\ding{193}~Phase 2: runs during both PTQ calibration and inference, reusing the fixed $\mathcal{A}$ to classify tokens and rearrange them into Dense, Intermediate, and Sparse groups.

\noindent\textit{Phase 1: active-channel identification (ACI).}
The goal of ACI is to identify a fixed channel set $\mathcal{A}$ that contains active channels carrying dominant energy of the tokens.
Using a fixed $\mathcal{A}$ provides a unified channel subspace for measuring token-wise energy concentration during both calibration and inference, which facilitates the subsequent branch-specific quantization strategy.

Before PTQ calibration, we perform a full-precision forward pass on the calibration set and randomly collect activation tokens $\mathbf{\tilde{X}}\in\mathbb{R}^{T\times D_{\mathrm{in}}}$ for a linear layer. For the $i$-th sampled token $\mathbf{\tilde{X}}_{i,:}$, we first select its high-energy channels $\mathcal{H}_i$ by taking the top-$\rho$ fraction of channels ranked by squared activation magnitude:
{\small
\begin{equation}
\mathcal{H}_{i}
=
\operatorname{Top}_{\rho}
\left(
\left\{\mathbf{\tilde{X}}_{i,j}^{2}\right\}_{j=1}^{D_{\mathrm{in}}}
\right),
\label{eq:tr_token_active}
\end{equation}}
where $\operatorname{Top}_{\rho}(\cdot)$ returns the indices of the largest $\rho D_{\mathrm{in}}$ elements, and $\rho$ is a small channel ratio. {We then compute a token-wise energy concentration ratio}: $\tilde{r}_i
=
\frac{
\sum_{j\in\mathcal{H}_{i}} \mathbf{\tilde{X}}_{i,j}^{2}
}{
\sum_{j=1}^{D_{\mathrm{in}}} \mathbf{\tilde{X}}_{i,j}^{2}
}$.
A \textit{high} concentration ratio $\tilde{r}_i$ means that the token energy is concentrated in a few token-specific channels, indicating a \textit{sparse} activation pattern. {Tokens with $\tilde{r}_i\ge r_S$ are collected into a sparse-token set $\mathbf{S} \in \mathbb{R}^{K\times D_{\mathrm{in}}}$, where $K$ denotes the number of tokens being selected and $K<T$.}

For each channel $j$, we compute its importance by the maximum squared activation over the sparse-token set $\mathbf{S}$:
{\small
\begin{equation}
g_j
=
\max_{i\in [0,K)}
\mathbf{{S}}_{i,j}^{2},
\quad
j=1,\ldots,D_{\mathrm{in}} .
\label{eq:tr_channel_score}
\end{equation}}
The layer-wise active-channel set $\mathcal{A}$ is then defined as: $\mathcal{A}
=
\operatorname{Top}_{\rho}
\left(
\left\{g_j\right\}_{j=1}^{D_{\mathrm{in}}}
\right)$.

\noindent\textit{Phase 2: token rearrangement with $\mathcal{A}$ (TRA).}
During PTQ calibration and inference, TR categorizes each input token using the fixed active-channel set $\mathcal{A}$. For the $i$-th token $\mathbf{X}_{i,:}$, we calculate the proportion of activation energy concentrated within the predefined active channels: $r_i
=
\frac{
\sum_{j\in\mathcal{A}} \mathbf{X}_{i,j}^{2}
}{
\sum_{j=1}^{D_{\mathrm{in}}} \mathbf{X}_{i,j}^{2}
}$.
{Tokens satisfying $r_i < r_D$, $r_D \le r_i < r_S$, and $r_i \ge r_S$ are classified and rearranged into $(\mathbf{X}_{D}, \mathbf{X}_{I}, \mathbf{X}_{S})$ for subsequent branch-specific quantization.
The thresholds $r_D$ and $r_S$ are hyperparameters. Notably, the fixed set $\mathcal{A}$ containing high-energy and important channels, also serves as the retained channel set in the subsequent channel pruning strategy.}

\subsection{Channel Pruning}
\label{subsec:channel_pruning}

\begin{wrapfigure}{r}{0.48\textwidth}
    \centering
    \vspace{-10pt}
    \includegraphics[width=\linewidth]{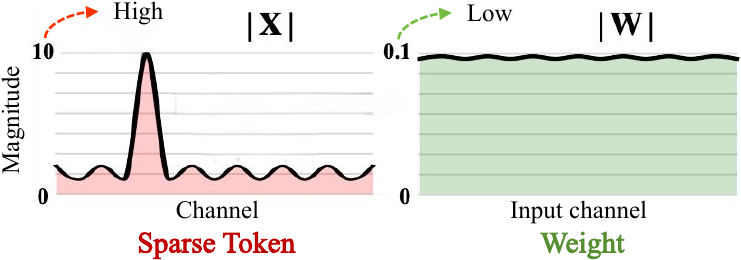}
    \vspace{-20pt}
    \caption{Distribution difference between sparse-token activation
    (left) and weight (right).}
    \vspace{-10pt}
    \label{fig:fig3a}
\end{wrapfigure}
\textbf{Motivation.}
Compared with weights, activations in VLMs generally exhibit a wider dynamic range and stronger channel-wise variations. This activation--weight distribution difference is particularly evident for sparse tokens, as illustrated in Fig.~\ref{fig:fig3a}.
Since the weight values vary within a relatively narrow range, the token activation pattern becomes a key factor in determining the multiplication result of activation and weight. For sparse tokens identified by TR, only a few active channels dominate the output, whereas many inactive channels contribute little. This motivates pruning the inactive channels of sparse tokens to eliminate redundant computation while preserving the dominant contribution from active channels.

\newpage
\begin{wrapfigure}{r}{0.48\textwidth}
    \centering
    \vspace{-17pt}
    \includegraphics[width=\linewidth]{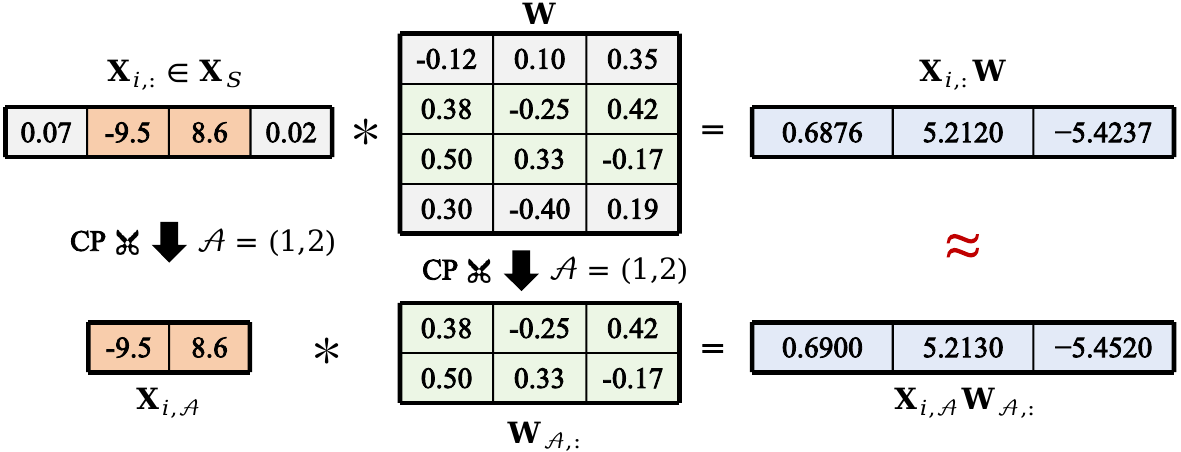}
    \vspace{-25pt}
    \caption{Example of matrix computation with channel pruning (CP) for a sparse token. Matrix computation \textit{w.} or \textit{w.o.} CP gives similar results.}
    \vspace{-0pt}
    \label{fig:fig3b}
\end{wrapfigure}
\noindent\textbf{Theory.}
Recall that $\mathcal{A}$ denotes the set of active channel indices. Let $\bar{\mathcal{A}}$ be its complement, containing the indices of \textit{inactive} channels.
For the $i$-th token $\mathbf{X}_{i,:}$, the linear output can be decomposed into active- and inactive-channel contributions as
{\small
\begin{equation}
\mathbf{X}_{i,:}\mathbf{W}
=
\mathbf{X}_{i,\mathcal{A}}\mathbf{W}_{\mathcal{A},:}
+
\mathbf{X}_{i,\bar{\mathcal{A}}}\mathbf{W}_{\bar{\mathcal{A}},:},
\label{eq:sp_decomposition}
\end{equation}}
where $\mathbf{X}_{i,\mathcal{A}}$ and $\mathbf{W}_{\mathcal{A},:}$ are the sub-matrices of $\mathbf{X}_{i,:}$ and $\mathbf{W}$ corresponding to the active channels in $\mathcal{A}$. The terms $\mathbf{X}_{i,\bar{\mathcal{A}}}$ and $\mathbf{W}_{\bar{\mathcal{A}},:}$ are defined analogously for the inactive channels.

Discarding the inactive-channel contribution introduces the following approximation error:
{\small
\begin{equation}
\begin{aligned}
\left\|
\mathbf{X}_{i,:}\mathbf{W}
-
\mathbf{X}_{i,\mathcal{A}}\mathbf{W}_{\mathcal{A},:}
\right\|_{2}
&=
\left\|
\mathbf{X}_{i,\bar{\mathcal{A}}}
\mathbf{W}_{\bar{\mathcal{A}},:}
\right\|_{2}
\le
\left\|\mathbf{X}_{i,\bar{\mathcal{A}}}\right\|_{2}
\left\|\mathbf{W}_{\bar{\mathcal{A}},:}\right\|_{2},
\end{aligned}
\label{eq:sp_error_bound}
\end{equation}}
where $\|.\|_2$ denotes the standard spectral norm. This bound shows that the pruning error is jointly controlled by inactive-channel activation energy and the norm of the associated weight submatrix.

According to the energy concentration ratio $r_i$, the inactive-channel activation energy satisfies
{\small
\begin{equation}
\left\|\mathbf{X}_{i,\bar{\mathcal{A}}}\right\|_2^2
=
(1-r_i)\left\|\mathbf{X}_{i,:}\right\|_2^2.
\label{eq:sp_inactive_energy}
\end{equation}}
For a sparse token $\mathbf{X}_{i,:}\in\mathbf{X}_{S}$, we have $r_i\ge r_S$. Therefore,
{\small
\begin{equation}
\left\|
\mathbf{X}_{i,:}\mathbf{W}
-
\mathbf{X}_{i,\mathcal{A}}\mathbf{W}_{\mathcal{A},:}
\right\|_2
\le
\sqrt{1-r_S}
\left\|\mathbf{X}_{i,:}\right\|_2
\left\|\mathbf{W}_{\bar{\mathcal{A}},:}\right\|_2.
\label{eq:sp_sparse_bound}
\end{equation}}
When the activation energy of a sparse token is highly concentrated in $\mathcal{A}$ (i.e., $r_S \approx 1$), its inactive-channel contribution has a limited influence on the output. We therefore approximate its output by retaining only the active-channel contribution:
{\small
\begin{equation}
\mathbf{X}_{i,:}\mathbf{W}
\approx
\mathbf{X}_{i,\mathcal{A}}\mathbf{W}_{\mathcal{A},:}.
\label{eq:sp_sparse_approx}
\end{equation}}
As illustrated in Fig.~\ref{fig:fig3b}, CP implements this approximation by retaining only the active activation channels and corresponding rows of the weight matrix, thereby greatly reducing the overall computation. In the following, we formally use $\mathbf{X}_{S,\mathcal{A}}$ to denote the \textit{pruned} sparse tokens with active channels $\mathcal{A}$ being selected from $\mathbf{X}_{S}$.

\subsection{Branch-specific Quantization}
\label{subsec:BQ}

{After TR and CP, the standard and sparse branches operate in two distinct channel spaces. The standard branch preserves the full $D_{\mathrm{in}}$-dimensional channel space, whereas the sparse branch performs computation only in the $|\mathcal{A}|$-dimensional active-channel subspace.
We therefore introduce specific transformations to separately adapt the activation/weight distributions in the two channel spaces.}

{According to the transformation-based quantization in Eq.~\ref{eq:comp_invariance}, we assign a full-space transformation $\mathbf{P}_1\in\mathbb{R}^{D_{\mathrm{in}}\times D_{\mathrm{in}}}$ to the standard branch and a subspace transformation $\mathbf{P}_2\in\mathbb{R}^{|\mathcal{A}|\times|\mathcal{A}|}$ to the sparse branch. For dense tokens $\mathbf{X}_D$, the quantized output is computed through the standard branch as}
{\small
\begin{equation}
\widehat{\mathbf{Y}}_D
=
Q\!\left(\mathbf{X}_D\mathbf{P}_1\right)
Q\!\left(\mathbf{P}_1^{-1}\mathbf{W}\right).
\label{eq:bq_dense_path}
\end{equation}}

For pruned sparse tokens $\mathbf{X}_{S,\mathcal{A}}$, the quantized output is computed in the active-channel subspace as
{\small
\begin{equation}
\widehat{\mathbf{Y}}_S
=
Q\!\left(\mathbf{X}_{S,\mathcal{A}}\mathbf{P}_2\right)
Q\!\left(\mathbf{P}_2^{-1}\mathbf{W}_{\mathcal{A},:}\right).
\label{eq:bq_sparse_path}
\end{equation}}

{Intermediate tokens exhibit mixed characteristics of dense and sparse tokens.}
To deal with this distribution, we route them through the two branches separately.
Let $\mathbf{M}_{\mathcal{A}}\in\{0,1\}^{D_{\mathrm{in}}}$ denote the binary mask of the active channels and let $\mathbf{M}_{\bar{\mathcal{A}}}=\mathbf{1}-\mathbf{M}_{\mathcal{A}}$. We define the full-dimensional residual component as
$\mathbf{X}_I^{\bar{\mathcal{A}}}=\mathbf{X}_I\odot\mathbf{M}_{\bar{\mathcal{A}}}$,
where $\odot$ denotes element-wise multiplication with $\mathbf{M}_{\bar{\mathcal{A}}}$ broadcast across intermediate tokens.
Before quantization, the output of intermediate tokens can be decomposed as
$\mathbf{X}_I\mathbf{W}
=
\mathbf{X}_I^{\bar{\mathcal{A}}}\mathbf{W}
+
\mathbf{X}_{I,\mathcal{A}}\mathbf{W}_{\mathcal{A},:}$.
Accordingly, the residual part $\mathbf{X}_I^{\bar{\mathcal{A}}}$ is processed by the standard branch, while the active-channel contribution is processed by the sparse branch:
{\small
\begin{equation}
\begin{aligned}
\widehat{\mathbf{Y}}_I
={}&
Q\!\left(\mathbf{X}_I^{\bar{\mathcal{A}}}\mathbf{P}_1\right)
Q\!\left(\mathbf{P}_1^{-1}\mathbf{W}\right)
+
Q\!\left(\mathbf{X}_{I,\mathcal{A}}\mathbf{P}_2\right)
Q\!\left(\mathbf{P}_2^{-1}\mathbf{W}_{\mathcal{A},:}\right).
\end{aligned}
\label{eq:bq_intermediate_path}
\end{equation}}

\begin{table*}[t]
\centering
\caption{Quantization results on Qwen2.5-VL-3B and Qwen2.5-VL-7B. SQ denotes SmoothQuant. SQ, MBQ, and MASQuant are \textit{not reported} at W3A3 because they do \textit{not} produce meaningful results. \textit{BFs} (\textit{Bit-FLOPs}) measures the theoretical computational cost per token, normalized to the FP16 baseline. \textit{Lower is better for BFs}. The best quantization results are shown in \textbf{bold}.}
\setlength{\tabcolsep}{0.8pt}
\resizebox{\linewidth}{!}{%
\begin{tabular}{l | c | cccccc|cc | cccccc|cc}
\toprule
\multirow{3}{*}{Method}& \multirow{3}{*}{Bits}
& \multicolumn{8}{c|}{Qwen2.5-VL-3B}
& \multicolumn{8}{c}{Qwen2.5-VL-7B} \\
\cmidrule(lr){3-10} \cmidrule(lr){11-18}
&
& MMMU & SEED & OCRB. & VizWiz & SciQA & TextVQA & Avg. & BFs
& MMMU & SEED & OCRB. & VizWiz & SciQA & TextVQA & Avg. & BFs \\
\midrule

FP16 & W16A16
& 42.2 & 69.9 & 79.3 & 69.1 & 81.9 & 77.9 & 70.0 & 1.0$\times$
& 46.7 & 73.0 & 83.8 & 70.8 & 88.4 & 82.9 & 74.3 & 1.0$\times$\\

\midrule
SQ & \multirow{7}{*}{W4A8}
& 25.6 & 55.7 & 66.9 & 57.5 & 72.1 & 63.9 & 56.9 & 0.38$\times$
& 37.8 & 62.7 & 70.2 & 61.5 & 83.3 & 71.1 & 64.4 & 0.36$\times$\\

MBQ &
& 41.2 & 58.2 & 66.9 & 65.0 & 76.7 & 73.4 & 63.5 & 0.38$\times$
& 43.3 & 67.7 & 74.1 & 64.3 & 86.0 & 74.8 & 68.3 & 0.36$\times$\\

MASQuant &
& \textbf{46.7} & 59.7 & 67.2 & 62.7 & 77.9 & 69.2 & 63.9 & 0.41$\times$
& 43.4 & 69.5 & 72.8 & 66.4 & 85.7 & 77.0 & 69.1 & 0.40$\times$\\

QuaRot &
& 45.9 & 69.2 & 78.6 & 67.2 & 80.1 & 77.4 & 69.7 & 0.38$\times$
& 46.7 & 72.4 & 83.2 & 68.6 & 87.4 & 82.7 & 73.5 & 0.36$\times$\\

SpinQuant &
& 46.2 & 69.4 & 78.7 & 67.4 & 80.3 & \textbf{77.6} & 69.9 & 0.38$\times$
& 47.1 & 72.5 & 83.4 & 68.7 & 87.5 & \textbf{83.0} & 73.7 & 0.36$\times$\\

FlatQuant &
& 46.6 & \textbf{69.7} & 78.8 & 67.6 & 80.7 & 77.0 & 70.0 & 0.49$\times$
& 46.8 & 72.6 & 83.1 & 68.8 & \textbf{87.8} & 82.1 & 73.5 & 0.44$\times$\\

\rowcolor{blue!10}TRPQuant &
& 46.6 & 69.5 & \textbf{79.0} & \textbf{68.2} & \textbf{81.3} & 77.4 & \textbf{70.3} & \textbf{0.31}$\times$
& \textbf{49.1} & \textbf{72.9} & \textbf{83.5} & \textbf{69.0} & \textbf{87.8} & 82.7 & \textbf{74.1} & \textbf{0.29}$\times$\\

\midrule
SQ & \multirow{7}{*}{W4A4}
& 23.3 & 0.0 & 0.0 & 0.0 & 0.0 & 0.0 & 3.9 & 0.25$\times$
& 24.8 & 0.0 & 0.2 & 0.0 & 0.7 & 0.0 & 4.3 & 0.25$\times$\\

MBQ &
& 25.0 & 0.0 & 0.0 & 0.0 & 0.0 & 0.0 & 4.2 & 0.25$\times$
& 26.7 & 3.0 & 0.5 & 0.0 & 0.9 & 0.0 & 5.2 & 0.25$\times$\\

MASQuant &
& 26.7 & 0.0 & 7.7 & 0.0 & 0.0 & 0.0 & 5.7 & 0.27$\times$
& 25.0 & 0.6 & 13.2 & 0.0 & 7.1 & 0.4 & 7.7 & 0.28$\times$\\

QuaRot &
& 39.8 & 65.1 & 75.1 & 62.7 & 75.6 & 73.0 & 65.2 & 0.25$\times$
& 44.0 & 69.9 & 80.9 & 66.6 & 84.9 & 79.7 & 71.0 & 0.25$\times$\\

SpinQuant &
& 40.5 & 65.9 & 75.7 & 63.1 & 76.3 & 73.7 & 65.9 & 0.25$\times$
& 44.6 & 70.3 & 81.3 & 66.9 & 85.3 & 80.0 & 71.4 & 0.25$\times$\\

FlatQuant &
& 41.3 & 67.2 & 76.9 & 65.0 & 78.4 & 75.9 & 67.5 & 0.36$\times$
& 44.7 & 72.0 & 81.8 & 68.5 & 87.2 & 81.2 & 72.5 & 0.33$\times$\\

\rowcolor{blue!10}TRPQuant &
& \textbf{43.6} & \textbf{68.9} & \textbf{78.7} & \textbf{65.5} & \textbf{81.0} & \textbf{77.2} & \textbf{69.2} & \textbf{0.22}$\times$
& \textbf{46.8} & \textbf{72.9} & \textbf{83.2} & \textbf{69.3} & \textbf{87.5} & \textbf{82.3} & \textbf{73.7} & \textbf{0.21}$\times$\\

\midrule

QuaRot & \multirow{4}{*}{W3A3}
& 27.2 & 48.3 & 59.1 & 43.8 & 47.6 & 52.0 & 46.3 & \textbf{0.19}$\times$
& 31.6 & 58.7 & 67.2 & 54.8 & 62.0 & 61.5 & 56.0 & 0.20$\times$\\

SpinQuant &
& 29.7 & 52.4 & 62.1 & 47.3 & 51.6 & 54.9 & 49.7 & \textbf{0.19}$\times$
& 33.1 & 60.4 & 69.1 & 56.8 & 65.2 & 64.0 & 58.1 & 0.20$\times$\\

FlatQuant &
& 34.0 & 60.3 & 66.1 & 55.7 & 61.6 & 61.4 & 56.5 & 0.30$\times$
& 35.1 & 65.1 & 73.2 & 60.9 & 71.5 & 68.4 & 62.3 & 0.27$\times$\\

\rowcolor{blue!10}TRPQuant &
& \textbf{40.1} & \textbf{67.0} & \textbf{75.3} & \textbf{64.2} & \textbf{71.5} & \textbf{71.9} & \textbf{65.0} & 0.20$\times$
& \textbf{43.3} & \textbf{70.7} & \textbf{78.8} & \textbf{65.8} & \textbf{81.1} & \textbf{79.6} & \textbf{69.9} & \textbf{0.18}$\times$\\

\bottomrule
\end{tabular}%
}
\vspace{-15pt}
\label{tab:qwen25vl_TRPq_combined}
\end{table*}

\begin{table*}[t]
\centering
\caption{Quantization results on Qwen3-VL-2B and Qwen3-VL-8B.
RTN and GPTQ are \textit{not reported} at W4A4 and W3A3 because they do
\textit{not} produce meaningful results.
}
\setlength{\tabcolsep}{0.8pt}
\resizebox{\linewidth}{!}{%
\begin{tabular}{l | c | cccccc|cc | cccccc|cc}
\toprule
\multirow{3}{*}{Method}& \multirow{3}{*}{Bits}
& \multicolumn{8}{c|}{Qwen3-VL-2B}
& \multicolumn{8}{c}{Qwen3-VL-8B} \\
\cmidrule(lr){3-10} \cmidrule(lr){11-18}
&
& MMMU & SEED & OCRB. & VizWiz & SciQA & TextVQA & Avg. & BFs
& MMMU & SEED & OCRB. & VizWiz & SciQA & TextVQA & Avg. & BFs \\
\midrule

FP16 & W16A16
& 40.3 & 71.7 & 74.2 & 67.2 & 82.4 & 79.6 & 69.2 & 1.0$\times$
& 52.9 & 73.8 & 75.8 & 68.8 & 92.8 & 80.9 & 74.1 & 1.0$\times$\\

\midrule
RTN & \multirow{6}{*}{W4A8}
& 30.8 & 62.3 & 63.1 & 54.7 & 65.2 & 61.9 & 56.3 & 0.38$\times$
& 47.1 & 70.1 & 65.6 & 64.4 & 86.1 & 71.9 & 67.5 & 0.36$\times$\\

GPTQ &
& 32.3 & 62.6 & 63.7 & 55.1 & 65.7 & 62.4 & 57.0 & 0.38$\times$
& 46.6 & 70.3 & 64.7 & 64.9 & 85.5 & 70.7 & 67.1 & 0.36$\times$\\

QuaRot &
& 37.7 & 68.3 & 72.4 & 63.1 & 72.8 & 76.9 & 65.2 & 0.38$\times$
& 50.7 & 71.9 & 75.1 & 66.3 & 88.6 & 78.4 & 71.8 & 0.36$\times$\\

SpinQuant &
& 38.7 & 69.3 & 72.9 & 64.1 & 74.4 & 77.8 & 66.2 & 0.38$\times$
& 51.2 & 72.4 & 75.6 & 66.8 & 89.6 & 78.9 & 72.4 & 0.36$\times$\\

FlatQuant &
& 38.5 & 70.7 & 74.1 & 65.9 & 76.0 & 78.3 & 67.2 & 0.47$\times$
& 51.5 & 73.0 & 76.8 & 67.7 & 90.9 & 79.2 & 73.2 & 0.42$\times$\\

\rowcolor{blue!10}TRPQuant &
& \textbf{39.9} & \textbf{71.4} & \textbf{74.6} & \textbf{67.2} & \textbf{80.5} & \textbf{79.9} & \textbf{68.9} & \textbf{0.33}$\times$
& \textbf{52.4} & \textbf{73.7} & \textbf{77.0} & \textbf{68.8} & \textbf{92.3} & \textbf{81.2} & \textbf{74.3} & \textbf{0.29}$\times$\\

\midrule

QuaRot & \multirow{4}{*}{W4A4}
& 29.2 & 57.8 & 64.1 & 52.1 & 57.9 & 64.1 & 54.2 & 0.25$\times$
& 44.2 & 66.8 & 69.7 & 58.9 & 71.8 & 70.2 & 63.6 & 0.25$\times$\\

SpinQuant &
& 33.2 & 63.4 & 69.1 & 56.8 & 66.1 & 69.9 & 59.8 & 0.25$\times$
& 47.7 & 69.8 & 72.6 & 62.3 & 76.1 & 73.5 & 67.0 & 0.25$\times$\\

FlatQuant &
& 35.9 & 68.3 & 74.2 & 63.5 & 74.9 & 76.0 & 65.4 & 0.34$\times$
& 51.3 & 72.2 & \textbf{77.1} & 65.7 & 88.9 & 78.4 & 72.2 & 0.31$\times$\\

\rowcolor{blue!10}TRPQuant &
& \textbf{37.6} & \textbf{71.0} & \textbf{75.0} & \textbf{66.3} & \textbf{75.3} & \textbf{78.1} & \textbf{67.2} & \textbf{0.24}$\times$
& \textbf{52.0} & \textbf{73.6} & 76.4 & \textbf{68.6} & \textbf{91.2} & \textbf{79.8} & \textbf{73.6} & \textbf{0.22}$\times$\\

\midrule

QuaRot & \multirow{4}{*}{W3A3}
& 27.0 & 23.3 & 52.0 & 10.9 & 20.1 & 32.2 & 27.6 & \textbf{0.19}$\times$
& 35.2 & 58.8 & 67.7 & 55.3 & 62.9 & 60.9 & 56.8 & 0.20$\times$\\

SpinQuant &
& 28.5 & 22.1 & 51.5 & 12.0 & 16.2 & 32.7 & 27.2 & \textbf{0.19}$\times$
& 38.2 & 63.9 & 70.3 & 58.8 & 69.9 & 65.9 & 61.2 & 0.20$\times$\\

FlatQuant &
& 27.1 & 17.5 & 49.2 & 12.2 & 13.2 & 31.1 & 25.0 & 0.28$\times$
& 39.1 & 68.2 & 71.8 & 63.9 & 76.1 & 72.6 & 65.2 & 0.26$\times$\\

\rowcolor{blue!10}TRPQuant &
& \textbf{29.9} & \textbf{61.0} & \textbf{73.4} & \textbf{59.8} & \textbf{59.2} & \textbf{70.5} & \textbf{59.0} & \textbf{0.19}$\times$
& \textbf{45.0} & \textbf{70.3} & \textbf{73.8} & \textbf{65.8} & \textbf{84.6} & \textbf{75.0} & \textbf{69.1} & \textbf{0.18}$\times$\\

\bottomrule
\end{tabular}%
}
\vspace{-5pt}
\label{tab:qwen3vl_TRPq_combined}
\end{table*}

\section{Experiments}
\subsection{Experimental Setups}
We evaluate TRPQuant on six VLMs, including Qwen2.5-VL~\citep{bai2025qwen25vltechnicalreport} (3B/7B), Qwen3-VL~\citep{bai2025qwen3} (2B/8B), and LLaVA-v1.5~\citep{liu2024improved} (7B/13B). Following recent works~\citep{wang2024q,li2025mbq,hu2026masquant,deng2026vlm}, we quantize only the LLM component.
{We compare TRPQuant with relevant and competitive methods including RTN~\citep{nagel2020up}, GPTQ~\citep{frantar2022gptq}, FlatQuant~\citep{sun2024flatquant}, SmoothQuant~\citep{xiao2023smoothquant}, MBQ~\citep{li2025mbq}, MASQuant~\citep{hu2026masquant}, QuaRot~\citep{ashkboos2024quarot}, SpinQuant~\citep{liu2024spinquant}, Q-VLM~\citep{wang2024q}, DuQuant~\citep{lin2024duquant}, and QSVD~\citep{wang2025qsvd}.
For a fair comparison, all methods are evaluated using their recommended configurations, with calibration samples drawn from the same ShareGPT4V-enhanced subset of COCO and under the same random seeds.}

The experiment benchmarks include MMMU~\citep{yue2023mmmu}, SEED-Bench~\citep{li2023seed}, OCRBench~\citep{liu2024ocrbench}, VizWiz~\citep{gurari2018vizwiz}, ScienceQA~\citep{lu2022learn}, and TextVQA~\citep{singh2019towards}. For the transformation matrices  $\mathbf{P}_1$ and $\mathbf{P}_2$ in TRPQuant, we adopt the learnable form from FlatQuant~\citep{sun2024flatquant}.
{We set the hyperparameter $\rho$ in TR to 0.05 and use $r_D=0.75$ across all settings. For $r_S$, we use a default value of 0.98.}
For simplicity and to avoid introducing additional stage-specific hyperparameters, we use the same $r_S$ in both phases.

\noindent{\textbf{Implementation details.} We randomly sample 128 examples from the ShareGPT4V COCO subset (random seed 42). We retain FlatQuant's initialization and optimization schedule for both the full-space transform $\mathbf{P}_1$ and the active-subspace transform $\mathbf{P}_2$. We modify the forward pass through token routing, multi-branch computation and selective channel pruning. Both transforms use the same calibration samples, though routing may assign them different numbers of tokens. We minimize the mean squared error between the reconstructed and original layer outputs using AdamW for 15 epochs with a batch size of 4 (480 updates per transform). The learning rate decays from 0.005 to $5\times10^{-6}$ on a cosine schedule. We use no warmup, early stopping or gradient accumulation.}

{At W3A3, W4A4 and W4A8, we use symmetric quantization with zero-point 0 for both weights and activations. We compute one scale per output channel for weights and one per token for activations. We round to the nearest integer and clamp to the quantization range as in Eq.~(\ref{eq:quant_def}). We apply the transforms to activations online and absorb their inverses into the weights offline.}

\subsection{Main Results}
\label{subsec:main_results}
\noindent\textbf{Results on Qwen2.5-VL.}
Table~\ref{tab:qwen25vl_TRPq_combined} reports quantization results on Qwen2.5-VL-3B/7B across six benchmarks, with Bit-FLOPs (BFs) measuring theoretical cost by accounting for operation counts and bit-widths. At W4A8, TRPQuant achieves the highest average scores of 70.3/74.1, closely matching the FP16 baselines of 70.0/74.3, while reducing BFs relative to FlatQuant by 36.7\%/34.1\% through channel pruning. At W4A4, while SQ, MBQ, and MASQuant mostly collapse to near-zero scores, TRPQuant achieves 69.2/73.7 (98.9\%/99.2\% of FP16) with only 0.22$\times$/0.21$\times$ BFs. It also outperforms FlatQuant by 1.7/1.2 points with 38.9\%/36.4\% lower cost. {At W3A3, TRPQuant achieves the highest average scores among the considered baselines, including QuaRot and SpinQuant, improving upon FlatQuant from 56.5/62.3 to 65.0/69.9 while reducing BFs from 0.30$\times$/0.27$\times$ to 0.20$\times$/0.18$\times$.}

\noindent\textbf{Results on Qwen3-VL.}
Table~\ref{tab:qwen3vl_TRPq_combined} reports quantization results on Qwen3-VL-2B/8B. At W4A8, TRPQuant surpasses all baselines on both model variants, achieving average scores of 68.9 (2B) and 74.3 (8B), which are nearly on par with the FP16 reference (69.2 and 74.1, respectively). At W4A4, both RTN and GPTQ produce meaningless results, and FlatQuant exhibits noticeable accuracy drops. TRPQuant remains the best-performing method, narrowing the FP16 gap to within one point on the 8B model (73.6 vs.\ 74.1). At W3A3, QuaRot, SpinQuant, and FlatQuant all suffer severe performance degradation on the 2B model, whereas TRPQuant achieves 59.0 on 2B and 69.1 on 8B, preserving 85.3\% and 93.3\% of their FP16 average scores, respectively.

\begin{wraptable}{r}{0.65\textwidth}
\centering
\vspace{-24pt}
\caption{Quantization results on LLaVA-v1.5-7B/13B.
}
\label{tab:llava_TRPq_quant_combined}
\setlength{\tabcolsep}{1.5pt}
\resizebox{\linewidth}{!}{%
\begin{tabular}{l|c|ccc|cc|ccc|cc}
\toprule
\multirow{2}{*}{Method} & \multirow{2}{*}{Bits}
& \multicolumn{5}{c|}{LLaVA-v1.5-7B}
& \multicolumn{5}{c}{LLaVA-v1.5-13B} \\
\cmidrule(lr){3-7}
\cmidrule(lr){8-12}
&
& SEED & VizWiz & SciQA & Avg. & BFs
& SEED & VizWiz & SciQA & Avg. & BFs \\
\midrule

FP16 & W16A16
& 66.2 & 54.3 & 70.0 & 63.5 & 1.0$\times$
& 68.3 & 57.3 & 74.7 & 66.8 & 1.0$\times$ \\

\midrule
DuQuant & \multirow{4}{*}{W4A8}
& 54.4 & 50.6 & 55.3 & 53.4 & 0.40$\times$
& 66.1 & 56.5 & 72.3 & 65.0 & 0.39$\times$ \\

Q-VLM &
& 46.1 & 48.7 & 53.2 & 49.3 & 0.38$\times$
& 64.2 & 55.7 & 68.4 & 62.8 & 0.38$\times$ \\

QSVD &
& 57.8 & 53.5 & 63.6 & 58.3 & 0.38$\times$
& 66.8 & 56.9 & \textbf{75.0} & \textbf{66.2} & 0.38$\times$ \\

\rowcolor{blue!10}
TRPQuant &
& \textbf{65.0} & \textbf{56.6} & \textbf{69.8} & \textbf{63.8} & \textbf{0.35}$\times$
& \textbf{67.7} & \textbf{57.0} & 74.0 & \textbf{66.2} & \textbf{0.36}$\times$ \\

\midrule
DuQuant & \multirow{4}{*}{W4A4}
& 51.5 & 49.8 & 54.8 & 52.0 & 0.27$\times$
& 64.6 & 55.3 & 67.2 & 62.4 & 0.27$\times$ \\

Q-VLM &
& 37.2 & 48.9 & 53.1 & 46.4 & 0.25$\times$
& 48.3 & 50.9 & 65.0 & 54.7 & 0.25$\times$ \\

QSVD &
& 55.1 & 53.6 & 57.7 & 55.5 & 0.25$\times$
& 67.0 & 56.8 & 67.8 & 63.9 & 0.25$\times$ \\

\rowcolor{blue!10}
TRPQuant &
& \textbf{64.8} & \textbf{55.5} & \textbf{69.5} & \textbf{63.3} & \textbf{0.24}$\times$
& \textbf{67.7} & \textbf{57.5} & \textbf{74.1} & \textbf{66.4} & \textbf{0.24}$\times$ \\

\midrule
DuQuant & \multirow{4}{*}{W3A3}
& 16.5 & 7.1 & 10.6 & 11.4 & 0.21$\times$
& 27.8 & 19.5 & 33.2 & 26.8 & 0.20$\times$ \\

Q-VLM &
& 7.4 & 0.0 & 0.8 & 2.7 & \textbf{0.19}$\times$
& 10.3 & 9.9 & 15.1 & 11.8 & \textbf{0.19}$\times$ \\

QSVD &
& 21.9 & 11.5 & 13.2 & 15.5 & \textbf{0.19}$\times$
& 26.4 & 22.3 & 37.2 & 28.6 & \textbf{0.19}$\times$ \\

\rowcolor{blue!10}
TRPQuant &
& \textbf{60.6} & \textbf{56.0} & \textbf{63.4} & \textbf{60.0} & 0.20$\times$
& \textbf{64.0} & \textbf{56.6} & \textbf{69.1} & \textbf{63.2} & 0.21$\times$ \\

\bottomrule
\end{tabular}%
}
\vspace{-10pt}
\end{wraptable}
\noindent\textbf{Results on LLaVA-v1.5.}
We further verify the generality of TRPQuant on the widely
adopted LLaVA-v1.5 architecture with 7B/13B parameter sizes, as shown in Table~\ref{tab:llava_TRPq_quant_combined}. TRPQuant achieves the highest average score under both W4A8 and W4A4 settings. On the 13B model, TRPQuant retains 99.4\% of the FP16 average score at W4A4 (66.4 vs.\ 66.8), substantially outperforming DuQuant, Q-VLM, and QSVD. At W3A3, all baselines experience significant accuracy drops, while TRPQuant maintains competitive performance with average scores of 60.0 on 7B and 63.2 on 13B models.

\newpage
\subsection{Ablation Study}
\label{subsec:ablation}

\noindent\textbf{Stability of Active-channel Set $\mathcal{A}$.}
PTQ typically relies on a limited calibration set. We evaluate
\begin{wraptable}{r}{0.43\textwidth}
    \centering
    \vspace{-20pt}
    \caption{Similarity of ACI results under different calibration set sizes ($N$) compared with calibration size of 128 (default).}
    \label{tab:stability}
    \setlength{\tabcolsep}{5pt}
    \resizebox{\linewidth}{!}{%
        \begin{tabular}{l|cccc}
        \toprule
        Sim. (\%) & \textbf{32} & \textbf{64} & \textbf{256} & \textbf{512}\\
        \midrule
        Qwen2.5-VL-7B & 95.5 & 95.7 & 96.4 & 96.3\\
        Qwen3-VL-8B & 95.2 & 94.9 & 95.5 & 95.8\\
        LLaVA-v1.5-7B & 92.9 & 93.4 & 93.2 & 94.1\\
        \bottomrule
        \end{tabular}%
    }
    \vspace{-20pt}
\end{wraptable}
the stability of ACI by computing the Jaccard similarity between active-channel sets selected under different calibration set sizes and those selected using the default 128 calibration samples. As shown in Table~\ref{tab:stability}, ACI produces highly consistent active-channel sets, with all similarities at least 92.9\%.

\noindent\textbf{Ablation of TR and CP.}
Table~\ref{tab:finegraint1} evaluates the effectiveness of TR and CP.
We start with the simple baseline FlatQuant, which uses one shared transformation for vision and language tokens.
For ``FlatQ+Modal'', we separate tokens into vision and language groups, which are processed by two different FlatQuant transformations.

\begin{wraptable}[13]{r}{0.54\textwidth}
    \centering
    \vspace{-28pt}
    \caption{Ablation study of core components (TR and CP) of TRPQuant at W3A3 on Qwen2.5-VL-7B.
    FlatQ (FlatQuant) is the baseline, for which all tokens (vision and language) share one transformation.
    ``FlatQ+Modal'' means that tokens are partitioned into two groups based on modality, which are processed by two different FlatQuant transformations.
    }
    \label{tab:finegraint1}
    \setlength{\tabcolsep}{6pt}
    \resizebox{\linewidth}{!}{%
        \begin{tabular}{l|ccc|cc}
        \toprule
        Method & MMMU & OCRB. & SciQA & Avg. & BFs\\
        \midrule
        FlatQ
        & 35.1 & 73.2 & 71.5 & 59.9 & 0.27$\times$\\
        \cmidrule(lr){1-6}
        FlatQ+Modal
        & 38.9 & 75.5 & 75.6 & 63.3 & 0.27$\times$\\
        \cmidrule(lr){1-6}
        FlatQ+TR
        & \textbf{43.6} & \textbf{78.8} & \textbf{81.5}
        & \textbf{68.0} & 0.27$\times$\\
        \cellcolor{blue!10}\makecell{FlatQ+TR+CP \\(TRPQuant)}
        & \cellcolor{blue!10}43.3
        & \cellcolor{blue!10}\textbf{78.8}
        & \cellcolor{blue!10}81.1
        & \cellcolor{blue!10}67.7
        & \cellcolor{blue!10}\textbf{0.18}$\times$\\
        \bottomrule
        \end{tabular}%
    }
\end{wraptable}
It shows that this modality-based token partitioning improves the average score from 59.9 to 63.3. Based on FlatQuant, we add our proposed token rearrangement module, separating tokens into dense, sparse and intermediate groups, which are then processed by two different FlatQuant transformations.
The result shows the superiority of our TR over the modality-level token partitioning. The reason is that TR performs fine-grained token partitioning and each group of tokens exhibits a more homogeneous distribution, improving quantization friendliness. Finally, we add channel pruning on ``FlatQ+TR'', giving our full model TRPQuant.
Compared with FlatQ+TR, incorporating CP technique maintains a comparable average score while clearly reducing BFs from $0.27\times$ to $0.18\times$.

\begin{wraptable}{r}{0.44\textwidth}
\centering
\vspace{-20pt}
\caption{Sensitivity to $r_S$ and $r_D$ on Qwen2.5-VL-7B at W3A3.}
\label{tab:threshold_sensitivity}
\small
\setlength{\tabcolsep}{3pt}
\renewcommand{\arraystretch}{0.92}
\resizebox{\linewidth}{!}{%
\begin{tabular}{c|c|cccc}
\toprule
\multirow{3}{*}{$r_S$} & Threshold & 1.00 & \cellcolor{blue!10}0.98 & 0.96 & 0.94 \\
\cmidrule(lr){2-6}
                       & Pruning   & 0.0\% & \cellcolor{blue!10}30.8\% & 45.3\% & 53.9\% \\
                       & Score     & 81.5 & \cellcolor{blue!10}81.1 & 75.6 & 68.1 \\
\midrule
\multirow{2}{*}{$r_D$} & Threshold & 0.90 & \cellcolor{blue!10}0.75 & 0.60 & 0.45 \\
\cmidrule(lr){2-6}
                       & Score     & 79.3 & \cellcolor{blue!10}\textbf{81.1} & 80.9 & 81.0 \\
\bottomrule
\end{tabular}%
}
\end{wraptable}
\noindent\textbf{Sensitivity of $r_S$ and $r_D$.}
{Table~\ref{tab:threshold_sensitivity}
reports the effect of $r_S$  on the pruning ratio and SciQA score, where the pruning ratio is the fraction of removed FLOPs over the original FLOPs. Setting $r_S=0.98$ removes 30.8\% of the FLOPs while retaining a SciQA score of 81.1, only 0.4 points below the unpruned setting. Further decreasing $r_S$ leads to more aggressive pruning but causes a substantial performance degradation. We therefore set $r_S=0.98$ by default. As shown in Table~\ref{tab:threshold_sensitivity}, the model is relatively robust to $r_D$ over the range from 0.45 to 0.75, with $r_D=0.75$ achieving the highest SciQA score of 81.1. Accordingly, we adopt $r_D=0.75$ as the default.}

\begin{table}[H]
\vspace{-10pt}
\centering
\caption{Sensitivity to (a) the active-channel proportion $\rho$ and (b) the calibration data source on Qwen2.5-VL-7B at W3A3. Jaccard measures the intersection over union of the active-channel sets obtained using ShareGPT4V COCO and ScienceQA as calibration data, averaged across layers.}
\label{tab:calibration_sensitivity}
\small\renewcommand{\arraystretch}{0.96}
\begin{tabular*}{\linewidth}{@{\extracolsep{\fill}}lrrrrr@{}}
\toprule
\multicolumn{6}{@{}l}{\textbf{(a) Active-channel proportion} \quad ShareGPT4V COCO}\\
$\rho$ & MMMU & ScienceQA & VizWiz & Avg. & BFs\\
\midrule
1\% & 39.8 & 79.9 & 62.7 & 60.8 & $0.17\times$\\
3\% & 41.2 & 80.5 & 64.9 & 62.2 & $0.18\times$\\
5\% & 43.3 & \textbf{81.1} & 65.8 & 63.4 & $0.18\times$\\
7\% & \textbf{43.6} & 80.8 & \textbf{66.5} & \textbf{63.6} & $0.19\times$\\
\midrule
\midrule
\multicolumn{6}{@{}l}{\textbf{(b) Calibration source} \quad $\rho=5\%$}\\
Source & MMMU & OCRBench & VizWiz & Avg. & Jaccard\\
\midrule
ShareGPT4V COCO & 43.3 & 78.8 & 65.8 & 62.6 & Reference\\
ScienceQA & 44.7 & 78.6 & 66.0 & 63.1 & 96.7\%\\
\bottomrule
\end{tabular*}
\end{table}

{\textbf{Active-channel proportion and calibration source.} For each setting in Table~\ref{tab:calibration_sensitivity}, we rebuild $\mathcal{A}$ and recalibrate both transforms at fixed thresholds and optimization settings. With the same 128 samples, raising $\rho$ from 1\% to 5\% improves the average score by 2.6 points. At 7\%, the additional gain is only 0.2 points, while BFs increase to $0.19\times$, supporting our choice of $\rho=5\%$ as a trade-off between accuracy and computational cost. Table~\ref{tab:calibration_sensitivity} (b) shows that replacing the ShareGPT4V COCO samples with randomly sampled examples from the ScienceQA dataset increases the average score by 0.5 points. The high mean Jaccard index of 96.7\% indicates that the active-channel sets used for token classification remain highly consistent across the two calibration sources.}

\subsection{Efficiency Evaluation}

\noindent\textbf{Single Kernel Efficiency.}
We evaluate the per-layer efficiency of TRPQuant on
different linear-layer
\begin{wraptable}{r}{0.6\textwidth}
\vspace{-20pt}
\centering
\caption{Speedup of the fused W4A16 kernel on linear layers of different shapes ($D_\mathrm{in}\times D_{\mathrm{out}}$). All experiments are conducted on an NVIDIA RTX 4090 GPU with batch size 1 and sequence length 2048.}
\label{tab:kernel_efficiency_combined}

\setlength{\tabcolsep}{2pt}
\resizebox{\linewidth}{!}{%
\begin{tabular}{l|c|ccc}
\toprule
Model & $D_\mathrm{in}\times D_{\mathrm{out}}$ & FP16 (ms) & TRPQuant (ms) & Speedup \\
\midrule
\multirow{4}{*}{Qwen3-VL-8B}
& 4096 $\times$ 1024   & 0.110 & 0.049 & \textbf{2.24}$\times$ \\
& 4096 $\times$ 4096   & 0.422 & 0.104 & \textbf{4.06}$\times$ \\
& 4096 $\times$ 12288  & 1.252 & 0.370 & \textbf{3.38}$\times$ \\
& 12288 $\times$ 4096  & 1.260 & 0.363 & \textbf{3.47}$\times$ \\
\midrule
\multirow{3}{*}{LLaVA-v1.5-7B}
& 4096 $\times$ 4096   & 0.428 & 0.110 & \textbf{3.89}$\times$ \\
& 4096 $\times$ 11008  & 1.138 & 0.340 & \textbf{3.35}$\times$ \\
& 11008 $\times$ 4096  & 1.127 & 0.343 & \textbf{3.28}$\times$ \\
\bottomrule
\end{tabular}%
}
\vspace{-7pt}
\end{wraptable}
shapes from Qwen3-VL-8B and LLaVA-v1.5-7B. As shown in Table~\ref{tab:kernel_efficiency_combined}, TRPQuant consistently accelerates linear computation across all evaluated shapes. The speedup primarily arises from reduced memory traffic in W4A16 weight loading and the reduced FLOP count of the sparse branch on active channels. TRPQuant achieves up to $4.06\times$ speedup on Qwen3-VL-8B and $3.89\times$ on LLaVA-v1.5-7B.
{These W4A16 kernel timings include the transformations and branch computations but exclude token classification and rearrangement.}

\begin{wraptable}{r}{0.47\textwidth}
    \centering
    \vspace{-20pt}
    \caption{Efficiency comparison on Qwen2.5-VL-7B using an RTX 4090 at W4A4. Latency and memory are measured with batch size 1 and sequence length 2048, while avg. score is averaged over six evaluation benchmarks.}
    \label{tab:speedup}

    \setlength{\tabcolsep}{2pt}
    \resizebox{\linewidth}{!}{%
        \begin{tabular}{l|c|c|c|c|c}
        \toprule
        Method & \makecell{Prefill\\(ms)} & Speedup
        & \makecell{Mem\\(GB)} & \makecell{Mem\\Reduction}
        & \makecell{Avg.\\Score}\\
        \midrule
        FP16 & 191.82 & 1.0$\times$ & 13.73 & 1.0$\times$ & 74.3\\
        \midrule
        MASQuant & 77.10 & 2.49$\times$ & 5.37 & 2.56$\times$ & 7.7\\
        FlatQuant & 84.23 & 2.28$\times$
        & \textbf{4.96} & \textbf{2.77}$\times$ & 72.5\\
        \cellcolor{blue!10}TRPQuant
        & \cellcolor{blue!10}\textbf{73.72}
        & \cellcolor{blue!10}\textbf{2.60}$\times$
        & \cellcolor{blue!10}5.10
        & \cellcolor{blue!10}2.69$\times$
        & \cellcolor{blue!10}\textbf{73.7}\\
        \bottomrule
        \end{tabular}%
    }
    \vspace{-10pt}
\end{wraptable}
\noindent\textbf{End-to-End Efficiency.}
To evaluate end-to-end efficiency, we implement a custom W4A4 CUDA kernel following the fused-kernel design in~\citep{li2024svdquant}, which integrates projection and quantization operators. Table~\ref{tab:speedup} compares prefill latency, GPU memory consumption, and quantization accuracy on Qwen2.5-VL-7B. Compared with FP16, TRPQuant achieves a $2.60\times$ prefill speedup and a $2.69\times$ memory reduction, while retaining an average score of 73.7, close to the FP16 score of 74.3. TRPQuant also runs faster than MASQuant and FlatQuant, and achieves substantially higher accuracy than MASQuant. Compared with FlatQuant, TRPQuant provides lower prefill latency and higher accuracy, with only a slight increase in memory usage.
{The reported prefill latency of TRPQuant accounts for all online operations, including token classification, rearrangement, activation transformations, and multi-branch computation.}

\section{Conclusion}
We presented TRPQuant, a token-adaptive PTQ framework that addresses the limitations of modality-level partitioning in VLM quantization. By leveraging channel-wise energy concentration, TRPQuant dynamically classifies tokens into Dense, Intermediate, and Sparse groups and applies tailored strategies: dense tokens retain all channels and follow the standard branch, sparse tokens undergo channel pruning and are processed via a sparse branch, and intermediate tokens are decomposed and handled by both branches. Extensive experiments demonstrate that TRPQuant achieves strong quantization accuracy while reducing theoretical computational overhead.

\noindent{Although TRPQuant substantially reduces theoretical computational cost, there remains room to further translate these computational savings into inference acceleration. In particular, during autoregressive decoding, fewer tokens are processed at each step, making it more challenging to amortize the overhead of token classification and rearrangement.}
Future work will explore hardware-aware optimizations for further inference acceleration on edge devices.

\clearpage
\subsection*{Acknowledgments}
This work is supported in part by the Fundamental Research Funds for the Central Universities (Nankai University, No. 070-63263249), and in part by the Natural Science Foundation of China (No. 62676206). The computational resources are supported by the Supercomputing Center of Nankai University (NKSC).

\subsection*{AI use statement}

In this work, we used generative AI tools for tasks including translation, and qualitative and thematic data analysis.
We have not used generative AI tools for tasks such as developing theoretical models or conceptual frameworks, formulating mathematical claims, providing critical ingredients for proving mathematical claims, writing of proofs, proposing or refining hypotheses, designing or providing feedback on research  methodology or experiments, implementing methods, and interpreting results,
and tasks including generating synthetic data sets, and cleaning dataset are not applicable to this work.
Additionally, we used generative AI tools for tasks like brainstorming, and searching for information. We have reviewed all AI-assisted work. For example, we checked LLM-generated information through a manual fact check. We take responsibility for the final content of this work,
including text, claims or artifacts produced with the aid of generative AI.

\subsection*{Reproducibility statement}

We provide the methodological and experimental details necessary to
reproduce TRPQuant throughout the paper. Section~\ref{sec:method}
describes the complete framework, including active-channel
identification, token rearrangement, channel pruning, and
branch-specific quantization. The experimental setup specifies the
evaluated models, benchmarks, baseline configurations, calibration
data, random seeds, and hyperparameters. Section~\ref{subsec:ablation}
further reports calibration-set stability, component ablations, and
threshold sensitivity, while the efficiency evaluation provides the
hardware and runtime settings used for latency measurements. All
baselines are evaluated using their recommended configurations under
the same calibration subset and random seeds.

\bibliographystyle{iclr2027_conference}
\bibliography{iclr2027_conference}

\end{document}